\documentclass[letterpaper]{article}
\usepackage{aaai2027}
\usepackage[hyphens]{url}
\usepackage{graphicx}
\usepackage{natbib}
\usepackage{caption}
\usepackage{booktabs}
\usepackage{amsmath}
\usepackage{amssymb}
\usepackage{xcolor}
\usepackage{colortbl}
\usepackage{tabularx}
\newcommand{\ours}{MedHorizon-SAGE}
\newcommand{\bench}{MedHorizon}
\newcommand{\capdata}{MedHorizonCaption}
\newcommand{\itdata}{MedHorizonInstruct}
\newcommand{\sampler}{SAGE Sampler}
\newcommand{\tabref}[1]{Table~\ref{#1}}
\newcommand{\figref}[1]{Figure~\ref{#1}}

\title{MedHorizon-SAGE: Sampling Evidence Units and Grounding Answers for Long Medical Video Understanding}
\author{
    Bodong Du\textsuperscript{\rm 1,\textdagger},
    Bowen Liu\textsuperscript{\rm 1,\textdagger},
    Xinpeng Ding\textsuperscript{\rm 2},
    Xiaomeng Li\textsuperscript{\rm 1,\textdaggerdbl}
}
\affiliations{
    \textsuperscript{\rm 1}The Hong Kong University of Science and Technology\\
    \textsuperscript{\rm 2}Xidian University\\
    \textsuperscript{\textdagger}Equal contribution\quad
    \textsuperscript{\textdaggerdbl}Corresponding author (eexmli@ust.hk)
}

\begin{document}
\maketitle

\begin{abstract}
Long medical video QA requires an MLLM to first locate sparse evidence in a full, untrimmed procedure and then ground an answer in it. This search is inherently coarse-to-fine: relevant clinical events are temporally sparse, while subtle findings may be visible in only a few frames within a relevant interval. We present \ours{}, a framework inspired by clinical video review. The \sampler{} first localizes question-relevant evidence units and then refines informative frames within each unit. A two-stage curriculum aligns localized findings with medical language and trains answer decisions from those findings; feedback from the frozen evidence-trained MLLM then optimizes the sampler for evidence access and answer utility. On \bench{}, under identical uniform 64-frame inputs, the curriculum raises accuracy from 35.99\% to 45.17\%, while removing visual input from the evidence-trained MLLM reduces accuracy to 28.17\%. Holding the MLLM fixed, evidence-unit sampling raises annotated-evidence hit rate from 40.75\% to 69.43\% and accuracy from 45.17\% to 49.32\%. A crossed sampler--MLLM comparison further shows that evidence-guided training amplifies the QA gain from better evidence selection. The complete system establishes the strongest non-oracle result among the evaluated systems, outperforming the strongest closed-source baseline on \bench{} by 8.22 points.
\end{abstract}

\section{Introduction}

\begin{figure}[!t]
\centering
\includegraphics[width=\linewidth]{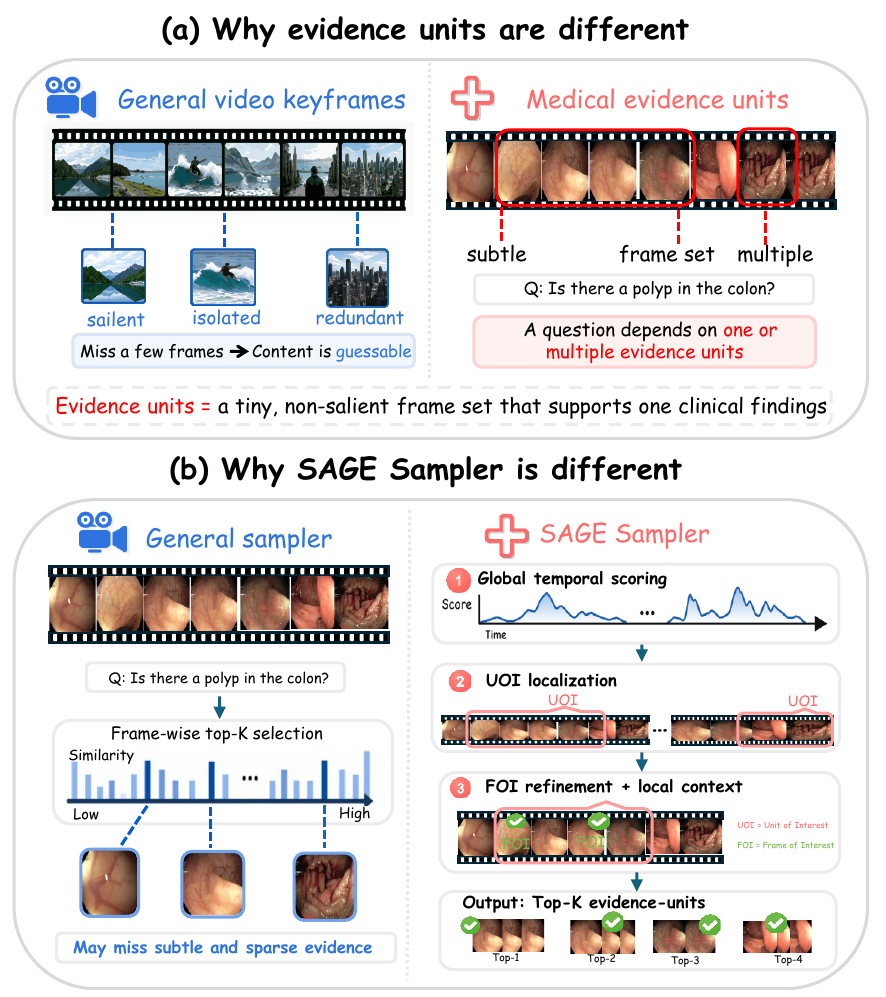}
\caption{Motivation for evidence units and the coarse-to-fine design of
\sampler{}. (a) Medical evidence can be subtle, temporally coherent, and
distributed across one or more compact frame sets. (b) \sampler{} first
localizes Units of Interest (UOIs), then refines Frames of Interest (FOIs)
with their local context to form evidence units under a fixed visual budget.}
\label{fig:access_grounding}
\end{figure}

Long medical video QA requires an MLLM to answer questions from full, untrimmed procedures. These videos contain long stretches of repetitive anatomical views; for questions with localized support, annotated evidence occupies only 0.166\% of a full video on average on \bench{}~\citep{du2026medhorizon}. The evidence-search difficulty is twofold: answer-relevant events are temporally sparse across a procedure, and subtle anatomical cues may appear in only a few views within a relevant interval. For a colonoscopy question about a polyp, this means first locating a suspicious withdrawal segment and then inspecting adjacent views. Missing the segment loses the event; retaining an uninformative view can still hide the finding.

\begin{figure}[!t]
\centering
\includegraphics[width=\linewidth]{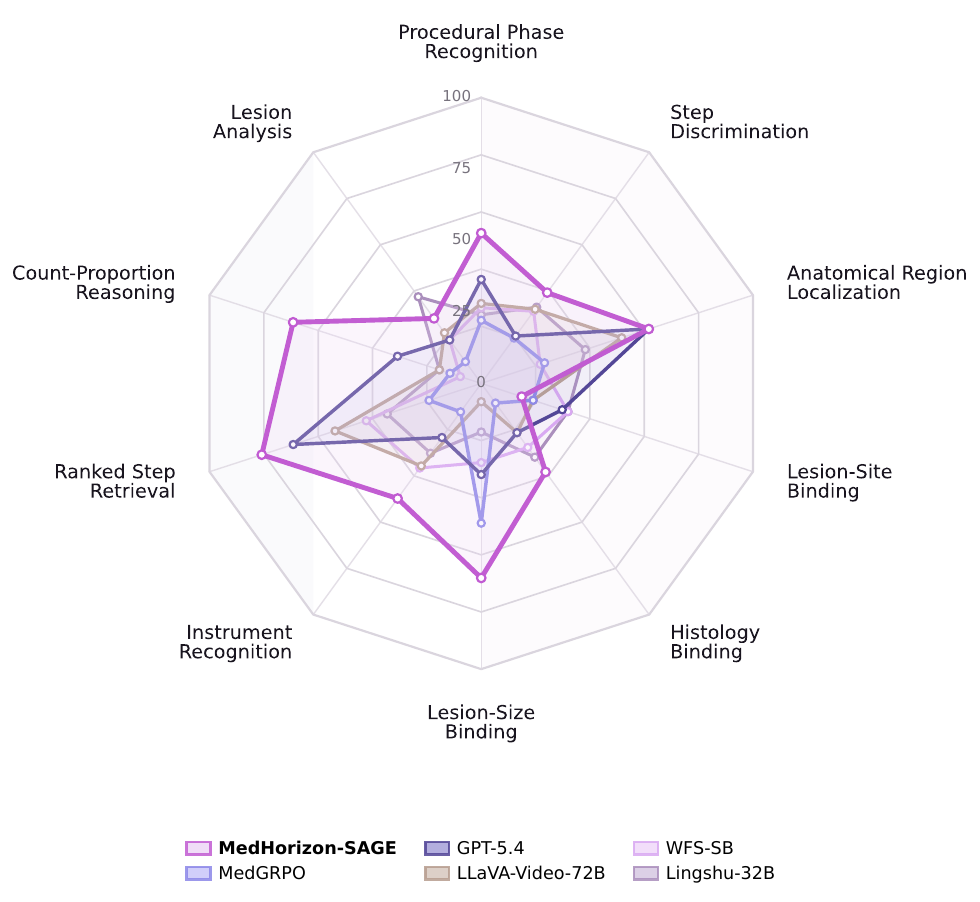}
\caption{Representative task-level accuracy on \bench{}; farther from the center is better. }
\label{fig:performance}
\end{figure}

General long-video MLLMs expand visual context through larger frame budgets, video instruction tuning, or visual-token compression~\citep{llavavideo,qwen3vl,internvl,minicpmv}. Yet enlarging or compressing the context does not identify which short interval contains sparse clinical evidence, leaving a video-level temporal-localization problem. Frame-efficient methods narrow the search through adaptive keyframes, keyframe-and-patch compression, or semantic-boundary selection~\citep{aks,vilamp,wfs}, but they are designed primarily for generic saliency, compression, or coverage rather than clinically decisive evidence. Even after a relevant interval is found, selecting an uninformative view can conceal a subtle finding, leaving a within-unit frame-selection problem. Medical video models and MLLMs strengthen clinical knowledge~\citep{lingshu,medgrpo,pitvqa,openbiomedvid,surgpub}, but domain specialization alone does not make an answer depend on the selected visual evidence; more broadly, MLLMs can answer some multimodal questions correctly without images~\citep{asadi2026mirage}. These gaps are sequential: locate the relevant interval, retain the revealing frames, and use them to answer. This leads to one central question: \emph{How can an MLLM first locate sparse, question-relevant evidence in a long medical video and then ground its answer in that evidence?}

To answer this question, we introduce \ours{}, built around the evidence unit as a shared interface between hierarchical sampling and answer grounding. An \emph{evidence unit} pairs a compact temporal interval with representative frames, specifying both where to inspect and what the MLLM observes; one question may require one or several units. As shown in \figref{fig:access_grounding}, the \sampler{} uses explicit temporal cues or question-conditioned global scoring to localize \emph{Units of Interest} (UOIs), which serve as coarse temporal proposals over the full video. Within each UOI, it identifies \emph{Frames of Interest} (FOIs) and retains their neighboring views as local context, producing refined evidence units that are ranked under a $K$-frame budget. A two-stage curriculum on \capdata{} and \itdata{} aligns localized and cross-frame findings with medical language before training answer prediction from those findings. Evidence-hit and downstream-QA rewards further favor sampled contexts that cover annotated evidence and lead to correct answers.

\ours{} establishes a clear overall lead on \bench{}, achieving the highest non-oracle accuracy among all evaluated systems. The task-level view in \figref{fig:performance} and our controlled comparisons further support the design. With the MLLM fixed, the \sampler{} improves hit rate by 28.68 points and accuracy by 4.15 points. Given the same 64 frames, evidence-guided training improves accuracy by 9.18 points, while removing visual input from the evidence-trained MLLM causes a 17.00-point drop. A crossed comparison shows that sampling gains depend on how the MLLM uses the selected frames. Overall, the complete system surpasses the strongest evaluated closed-source baseline by a substantial 8.22 points.

Our contributions are fourfold:
\begin{itemize}
\item We construct two procedure-disjoint training corpora: \capdata{} for localized clinical evidence alignment and \itdata{} for evidence-conditioned answer instruction tuning. Five overlap checks confirm that benchmark procedure evidence is not reused.

\item We introduce \ours{}, an evidence-unit framework that couples a coarse-to-fine \sampler{} with an evidence-trained MLLM. It structures long medical video understanding as a video $\rightarrow$ unit $\rightarrow$ frame $\rightarrow$ answer hierarchy.

\item We develop an evidence-guided training recipe for both components. A two-stage curriculum first aligns localized findings and then trains answer prediction, while GRPO uses evidence-hit, answer-accuracy, and format rewards from a frozen MLLM to optimize the sampler.

\item Controlled fixed-input, fixed-MLLM, and crossed comparisons isolate the effects of evidence-guided training and evidence-unit sampling. Training adds 9.18 accuracy points under identical frames; sampling adds 28.68 hit-rate points and 4.15 accuracy points with a fixed MLLM; and the complete system surpasses the strongest evaluated closed-source baseline on \bench{} by 8.22 points.
\end{itemize}
\section{Related Work}

\subsection{General Long-Video Understanding}

General video MLLMs extend video understanding through longer visual contexts, video instruction tuning, and visual-token compression~\citep{llavavideo,qwen3vl,internvl,minicpmv}. LongVideoBench, Video-MME, and MVBench evaluate video-language understanding across diverse durations and tasks~\citep{longvideobench,videomme,mvbench}. These advances increase accessible context, but do not identify the short interval that contains answer-relevant evidence in a full procedure.

Frame-efficient methods address this bottleneck through adaptive keyframe sampling, keyframe-and-patch compression, semantic-boundary selection, panel-based summarization, and learned temporal policies~\citep{aks,vilamp,wfs,doorenbos2026video,yang2026longvt,tang2026tspo}. These methods improve efficiency and temporal coverage, but are not designed around the joint demands of sparse clinical events, subtle local findings, and evidence-conditioned answering. The \sampler{} instead represents evidence as question-conditioned temporal units, selects frames within each unit, and optimizes selection with both evidence-hit and downstream-QA feedback.

\subsection{Medical Video Understanding}

Medical video understanding spans surgical workflow analysis~\citep{ophnet}, procedure question answering~\citep{pitvqa}, medical video-language learning~\citep{openbiomedvid,surgpub}, and medical MLLMs~\citep{lingshu,medgrpo}. These directions strengthen clinical knowledge and task-specific reasoning. Unlike image or pre-trimmed clip settings, however, full-procedure QA must find sparse evidence amid repetitive anatomical views before interpreting it. \bench{} brings this requirement into medical video QA by asking models to locate evidence in full procedures and answer from the resulting observations~\citep{du2026medhorizon}.

Evidence localization and evidence use are distinct. High multimodal QA accuracy need not imply reliance on the visual input~\citep{asadi2026mirage}. General vision-language systems provide a useful training template by separating modality alignment from visual instruction tuning~\citep{blip2,llava}. We adapt this template to long medical videos: the first stage aligns localized and cross-frame clinical findings with medical language, and the second trains answer decisions from those findings. Coupled with hierarchical sampling, this design links evidence found in a full procedure to the final clinical answer.
\begin{figure*}[!t]
\centering
\includegraphics[width=0.99\textwidth]{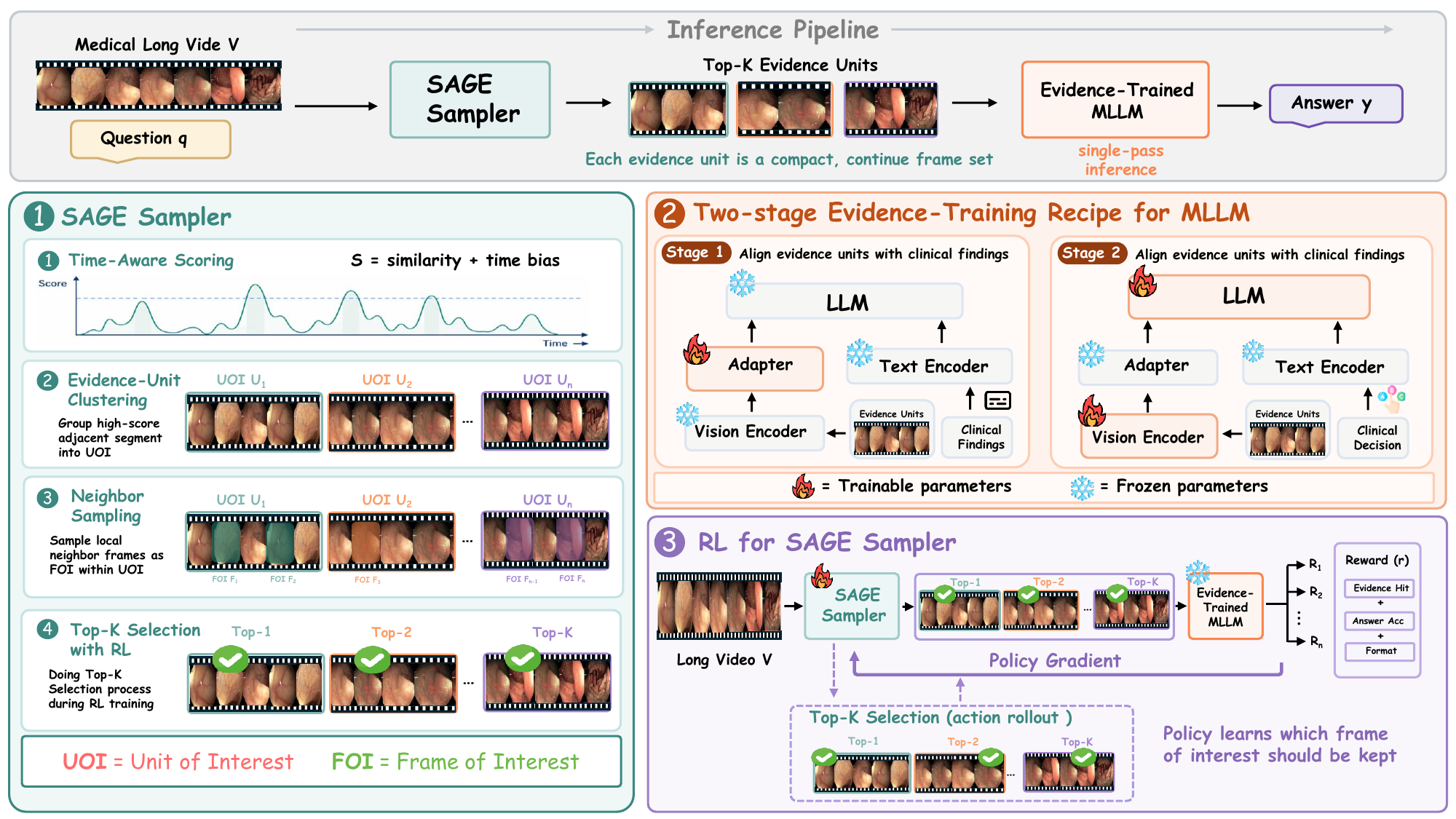}
\caption{Overview of \ours{}. The system follows a video-to-unit-to-frame hierarchy before grounding an answer in the selected visual content. \textbf{Left:} the \sampler{} performs time-aware scoring, groups adjacent high-score segments into Units of Interest (UOIs), refines Frames of Interest (FOIs) with local context, and selects ranked evidence units whose combined representation satisfies a $K$-frame budget. \textbf{Upper right:} the two-stage recipe first aligns visual evidence by training the adapter and then tunes the vision encoder and LLM for answer prediction. \textbf{Lower right:} with the evidence-trained MLLM frozen, reinforcement learning updates the sampler using evidence-hit, answer-accuracy, and output-format rewards.}
\label{fig:method_overview}
\end{figure*}

\section{Method}
\label{sec:method}

\subsection{Overview}

As shown in \figref{fig:method_overview}, \ours{} contains an \textbf{evidence-unit sampler} and an \textbf{evidence-trained MLLM}. We first construct evidence-centric corpora and use them to train the MLLM through localized evidence alignment followed by answer instruction tuning. We then freeze the MLLM and optimize the sampler, which performs video-level temporal localization followed by within-unit frame selection, using evidence-hit, answer-accuracy, and output-format rewards.

\subsection{Problem Formulation}
\label{sec:problem_formulation}

Let $V=\{(x_i,t_i)\}_{i=1}^{N}$ denote a full-procedure video with frames $x_i$ and timestamps $t_i$. Each video is paired with a question $q$, four answer options $\mathcal{O}=\{o_A,o_B,o_C,o_D\}$, and a correct label $a^{\star}\in\{A,B,C,D\}$. Because $N$ far exceeds the visual budget, the MLLM may observe at most $K$ frames.

Let $I_j=[\tau_j^{\mathrm{s}},\tau_j^{\mathrm{e}}]$ be a compact temporal interval, and let $\mathcal{X}(I_j)=\{x_i\mid t_i\in I_j\}$ denote its frames. We define an evidence unit as
\begin{equation}
U_j \triangleq (I_j,S_j), \qquad S_j\subseteq\mathcal{X}(I_j).
\end{equation}
Here, $I_j$ specifies where to inspect, while $S_j$ specifies which views represent the clinical observation. A question may require one unit or a collection of units $\mathcal{U}$. Given $(V,q)$, the sampler $g_\phi$ predicts a collection $\widehat{\mathcal{U}}$ and assembles its frame representation $\widehat{S}$ under the budget:
\begin{equation}
\widehat{\mathcal{U}}=g_\phi(V,q;K), \qquad
\widehat{S}=\bigcup_{U_j\in\widehat{\mathcal{U}}} S_j,\quad |\widehat{S}|\leq K.
\end{equation}
The MLLM then predicts
\begin{equation}
\widehat{a}=\arg\max_{a\in\{A,B,C,D\}}
p_\theta(a\mid \widehat{S},q,\mathcal{O}).
\end{equation}
Annotated evidence intervals are used only to supervise and evaluate selection; they are not available to $g_\phi$ at inference. Thus, $g_\phi$ controls where the MLLM observes, while $p_\theta$ controls how the selected evidence determines the answer.

\subsection{Evidence-Centric Corpora}
\label{sec:data_construction}

We construct two corpora for the complementary capabilities required by medical long video understanding. \capdata{} teaches the model to describe localized clinical evidence, while \itdata{} teaches it to derive an answer from that evidence; both remain disjoint from benchmark evidence.

\capdata{} contains evidence-centric captions. Each example pairs a localized temporal region or evidence frame set with a concise clinical finding, such as a surgical phase, instrument, bowel-preparation category, lesion attribute, or cross-frame procedural relation. Unlike generic video captions, these captions are answer-centric: they name the observation that a downstream question would need, rather than describing every visible detail.

\itdata{} contains multiple-choice instruction examples. Each example follows the target evaluation format, with a question, four candidate answers, and a one-token label. The answer distribution is balanced across A/B/C/D, and the task distribution is aligned with the benchmark task families so that instruction tuning learns the same evidence-to-answer skills evaluated at test time.

To use limited public full-procedure videos without reusing benchmark procedure evidence, we enforce a procedure-disjoint protocol. We remove exact question, QA, and relation signatures, exact evidence-window matches, and all closed-interval overlap with benchmark evidence. The final split contains 9,784 training and 1,223 validation examples for evidence captioning, and 19,568 training and 1,223 validation examples for instruction tuning. The protocol audit reports zero overlap under all five checks.

\subsection{Grounding Answers in Evidence with Two-Stage Training}
\label{sec:two_stage}

Following progressive alignment-to-instruction training~\citep{llava,llavaonevision2,cambrians}, we specialize Stage 1 for localized clinical evidence alignment and Stage 2 for evidence-grounded answer prediction.

The MLLM represents the selected frame set $S$ as a sequence of projected visual tokens. DINOv3 ConvNeXt-Large extracts dense visual features~\citep{dinov3}, and a lightweight vision-language adapter projects their pooled representation into the LLM embedding space:
\begin{equation}
z_S = P_\theta\left(\mathrm{Pool}\left(F_{\mathrm{vis}}(S)\right)\right),
\end{equation}
where $F_{\mathrm{vis}}$ is the visual backbone, $P_\theta$ is the adapter, and $z_S$ is the visual prefix consumed by the LLM. The answer prompt is formed by concatenating $z_S$ with the question and the four answer options. This gives a single MLLM interface for both training stages and inference.

Stage 1 performs evidence-language alignment on \capdata{}. As illustrated in the upper-right panel of \figref{fig:method_overview}, the vision encoder, text encoder, and LLM remain frozen while the vision-language adapter is optimized to encode the clinical finding needed by downstream questions. Given evidence frames and a target finding $c$, the MLLM learns
\begin{equation}
\mathcal{L}_{\mathrm{cap}} = -\sum_{t}\log p_\theta(c_t \mid z_S, c_{<t}),
\end{equation}
This stage aligns the projected visual evidence with concise clinical descriptions while leaving the backbone and LLM unchanged.

Stage 2 performs answer-token instruction tuning on \itdata{}. The aligned adapter and text encoder are fixed, while the vision encoder and LLM are optimized to turn localized evidence into a clinical decision. Each sample contains a question and four options, but the loss is applied only to the final answer token. The MLLM learns
\begin{equation}
\mathcal{L}_{\mathrm{QA}} = -\log p_\theta(a^\star \mid z_S, q, o_A,o_B,o_C,o_D),
\end{equation}
This turns the Stage-1 visual prefix into a decision-making signal: the same projected evidence that was aligned to findings must now support comparison among candidate answers.

The two stages first establish a clinically meaningful visual--language interface and then train answer grounding through that interface.

\subsection{Coarse-to-Fine Evidence-Unit Sampler}
\label{sec:sampler}

The \sampler{} operates at two scales. A coarse temporal stage searches the full procedure and groups question-relevant candidates into compact intervals, addressing sparse evidence access under a limited visual budget. A fine-grained stage then selects locally informative frames from each interval, retaining clear views of subtle findings together with the context needed to interpret them.

\paragraph{Temporal routing and scoring.}
The sampler first converts a full video into a candidate frame set $\mathcal{C}=\{(x_i,t_i)\}_{i=1}^{N}$. Given question $q$, a lightweight router determines whether the question contains an explicit temporal cue, such as a stated second range or procedure interval. If an interval $I_q$ is present, the sampler uses it as a soft temporal prior; otherwise, it searches globally over $\mathcal{C}$.

Each candidate receives a query-conditioned score that combines visual relevance and temporal compatibility, corresponding to Step 1 in the left panel of \figref{fig:method_overview}:
\begin{equation}
s_i = f_\phi(x_i,q) + \alpha\, b(t_i, q),
\end{equation}
where $f_\phi$ measures visual-textual evidence relevance and $b(t_i,q)$ is a temporal bias. For explicit-time questions, $b(t_i,q)$ is high near the routed interval and decays outside it. For no-time questions, $b(t_i,q)$ is uniform, so the score is driven by evidence relevance.

\paragraph{Video-level temporal localization.}
The sampler merges temporally adjacent high-score candidates into intervals $\{I_k\}$. We refer to each candidate interval as a \emph{Unit of Interest} (UOI): a compact temporal proposal for a potential clinical event that reduces the full-procedure search space without yet committing to its final frame representation.

\paragraph{Within-unit frame selection.}
Within each UOI $I_k$, the sampler ranks frame anchors by query-conditioned relevance. The selected anchors are \emph{Frames of Interest} (FOIs), around which the sampler retains neighboring frames as local context; sampling the full UOI remains an alternative action when broader context is useful. These frames form $S_k$ and complete the evidence unit $U_k=(I_k,S_k)$. The sampler then ranks the refined units and selects a collection whose combined frame representation contains at most $K$ frames.

The sampler defines a budget-constrained policy over evidence-unit collections and their frame representations:
\begin{equation}
(\mathcal{U},S)\sim\pi_\phi(\cdot\mid V,q;K),
\qquad |S|\leq K.
\end{equation}
During training, $g_\phi$ is realized by this stochastic policy; at inference, it uses the corresponding deterministic selection rule. We train the policy with Group Relative Policy Optimization (GRPO)~\citep{deepseekmath}, comparing multiple sampled contexts for the same question without a separate value model. For each training pair $(V,q)$, the current policy samples a group $\{(\mathcal U_g,S_g)\}_{g=1}^{G}$ through neighbor- and unit-level actions. The evidence-trained MLLM is frozen during these rollouts, so only the sampler policy is updated. Each context receives a scalar reward
\begin{equation}
R_g=r_{\mathrm{QA}}(S_g,q)+\lambda_{e}r_{\mathrm{evid}}(S_g,q)
+\lambda_{f}r_{\mathrm{fmt}}(S_g,q),
\end{equation}
where $r_{\mathrm{evid}}$ rewards subsets whose frames intersect the evidence window, $r_{\mathrm{QA}}$ rewards contexts that lead the MLLM to the correct answer, and $r_{\mathrm{fmt}}$ verifies that the response follows the required answer-token format. We normalize rewards within the group to obtain the relative advantage
\begin{equation}
A_g=\frac{R_g-\mathrm{mean}(\{R_j\}_{j=1}^{G})}
{\mathrm{std}(\{R_j\}_{j=1}^{G})+\delta}.
\end{equation}
The sampler is then updated with the clipped GRPO objective:
\begin{equation}
\begin{aligned}
\mathcal{J}_{\mathrm{GRPO}}(\phi)
=\mathbb{E}\Bigg[\frac{1}{G}\sum_{g=1}^{G}
&\min\!\left(\rho_g A_g,\rho_g^{\mathrm{clip}}A_g\right)\\
&-\beta D_{\mathrm{KL}}(\pi_\phi\|\pi_{\mathrm{ref}})\Bigg],
\end{aligned}
\end{equation}
where $\rho_g=\pi_\phi(\mathcal{U}_g,S_g\mid V,q;K)/\pi_{\phi_{\mathrm{old}}}(\mathcal{U}_g,S_g\mid V,q;K)$ and $\rho_g^{\mathrm{clip}}=\mathrm{clip}(\rho_g,1-\epsilon,1+\epsilon)$. The evidence reward teaches localization, the QA reward discourages coverage that does not support a grounded answer, and the format reward suppresses invalid outputs. Group-relative normalization makes the update depend on which sampled context is better for the same question rather than on the absolute reward scale.

At inference, the \sampler{} applies temporal routing and scoring, constructs candidate intervals, refines their frame representations, and selects ranked units until the $K$-frame budget is reached. The resulting frame set is then passed to the evidence-trained MLLM for answer prediction.
\section{Experiments}
\label{sec:experiments}
\begin{table*}[t]
\centering
\renewcommand{\arraystretch}{1.08}
\setlength{\tabcolsep}{1pt}
\resizebox{\textwidth}{!}{%
\scriptsize
\begin{tabular}{@{}l c c c c c c c c c c c c c c c c c@{}}
\toprule
\textbf{Model} & \textbf{Size} & \textbf{Input} & \textbf{Hit} & \textbf{Ov.} & \multicolumn{8}{c}{\textbf{Fine-grained Understanding}} & \multicolumn{5}{c}{\textbf{Semantic Reasoning}} \\
\cmidrule(lr){6-13}\cmidrule(lr){14-18}
 & & & & & PR & SD & RL & BPQ & LLS & Site & Hist & Size & IR & WR & RSR & CPR & LA \\
\midrule
\multicolumn{18}{@{}l@{}}{\hspace{3pt}$\blacktriangledown$\ \itshape General-Purpose MLLMs (Closed-Source)} \\
Gemini-3.1-Pro-Preview~\citep{gemini3propreview} & -- & 1 FPS & 98.95 & 41.10 & 33.30 & 31.20 & 40.00 & 59.00 & 61.50 & 21.30 & 31.90 & 48.90 & 62.60 & 61.50 & 69.20 & 30.80 & 0.00 \\
GPT-5.4~\citep{gpt54} & -- & 1 FPS & 98.95 & 32.60 & 36.40 & 20.50 & 61.70 & 41.00 & 20.50 & 29.80 & 21.30 & 31.90 & 23.40 & 38.50 & 69.20 & 30.80 & 18.80 \\
GPT-5.4-mini~\citep{gpt54mini} & -- & 1 FPS & 98.95 & 31.20 & 35.00 & 17.00 & 58.30 & 38.50 & 0.00 & 17.00 & 19.10 & 17.00 & 34.50 & 42.30 & 57.70 & 11.50 & 18.80 \\
\midrule
\multicolumn{18}{@{}l@{}}{\hspace{3pt}$\blacktriangledown$\ \itshape General-Purpose MLLMs (Open-Source)} \\
LLaVA-Video-72B~\citep{llavavideo} & 72B & 1 FPS & 98.95 & 29.40 & 28.00 & 32.10 & 51.70 & 41.00 & 2.60 & 19.10 & 21.30 & 6.40 & 35.70 & 30.80 & 53.80 & 15.40 & 21.90 \\
InternVL3.5-8B~\citep{internvl} & 8B & 64 & 43.44 & 27.00 & 24.40 & 29.50 & 25.00 & 38.50 & 12.80 & 17.00 & 34.00 & 17.00 & 30.20 & 38.50 & 65.40 & 19.20 & 28.10 \\
Qwen3-VL-8B~\citep{qwen3vl} & 8B & 1 FPS & 98.95 & 26.20 & 23.60 & 30.40 & 25.00 & 35.90 & 5.10 & 25.50 & 34.00 & 21.30 & 29.40 & 34.60 & 65.40 & 3.80 & 21.90 \\
\midrule
\multicolumn{18}{@{}l@{}}{\hspace{3pt}$\blacktriangledown$\ \itshape Specialized Long-Video Methods} \\
WFS-SB~\citep{wfs} & 8B & 128 & 41.67 & 28.10 & 26.50 & 31.20 & 21.70 & 38.50 & 5.10 & 31.90 & 27.70 & 27.70 & 36.60 & 15.40 & 42.30 & 7.70 & 18.80 \\
AKS~\citep{aks} & 8B & 128 & 67.42 & 27.30 & 25.00 & 31.20 & 30.00 & 35.90 & 2.60 & 29.80 & 23.40 & 31.90 & 34.00 & 15.40 & 50.00 & 7.70 & 18.80 \\
ViLAMP~\citep{vilamp} & 8B & 128 & 72.16 & 27.00 & 24.80 & 30.40 & 21.70 & 38.50 & 5.10 & 31.90 & 25.50 & 27.70 & 35.30 & 15.40 & 42.30 & 7.70 & 18.80 \\
Video-Panels~\citep{doorenbos2026video} & 8B & 128 & 59.45 & 27.85 & 26.10 & 25.90 & 38.30 & 38.50 & 0.00 & 31.90 & 17.00 & 14.90 & 38.30 & 19.20 & 50.00 & 7.70 & 21.90 \\
TSPO~\citep{tang2026tspo} & 7B & 64 & 27.35 & 26.42 & 24.60 & 27.70 & 43.30 & 41.00 & 2.60 & 2.10 & 4.30 & 31.90 & 34.90 & 42.30 & 53.80 & 11.50 & 6.20 \\
LongVT~\citep{yang2026longvt} & 7B &  512 & 60.82 & 25.86 & 25.50 & 25.90 & 40.00 & 38.50 & 0.00 & 23.40 & 17.00 & 25.50 & 26.80 & 30.80 & 50.00 & 15.40 & 15.60 \\
VideoLLaMA3~\citep{zhang2025videollama} & 7B & 128 & 60.82 & 22.67 & 25.10 & 18.80 & 36.70 & 20.50 & 7.70 & 29.80 & 8.50 & 10.60 & 22.60 & 15.40 & 26.90 & 7.70 & 34.40 \\

\midrule
\multicolumn{18}{@{}l@{}}{\hspace{3pt}$\blacktriangledown$\ \itshape Medical MLLMs} \\
Lingshu-32B~\citep{lingshu} & 32B & 1 FPS & 98.95 & 27.90 & 24.00 & 33.00 & 38.30 & 35.90 & 12.80 & 31.90 & 31.90 & 17.00 & 30.20 & 50.00 & 34.60 & 15.40 & 37.50 \\
Hulu-Med-7B~\citep{hulumed} & 7B & 1 FPS & 98.95 & 26.20 & 25.70 & 17.00 & 26.70 & 38.50 & 20.50 & 25.50 & 55.30 & 25.50 & 23.80 & 30.80 & 34.60 & 23.10 & 25.00 \\
MedGRPO~\citep{medgrpo} & 7B & 1 FPS & 98.95 & 20.10 & 22.10 & 19.60 & 23.30 & 35.90 & 12.80 & 19.10 & 8.50 & 48.90 & 12.30 & 26.90 & 19.20 & 11.50 & 9.40 \\
\midrule
\multicolumn{18}{@{}l@{}}{\hspace{3pt}$\blacktriangledown$\ \itshape \ours{} } \\
\textbf{\ours{} MLLM} & 8B & \textbf{\sampler{}} & \textbf{69.43} & \textbf{49.32} & \textbf{52.61} & \textbf{39.29} & \textbf{61.67} & 38.46 & \textbf{64.10} & \textbf{14.89} & 38.30 & 68.09 & \textbf{49.79} & 11.54 & \textbf{80.77} & \textbf{69.23} & 28.12 \\
\ours{} MLLM & 8B & Oracle & 100.00 & 52.19 & 56.29 & 49.11 & \textbf{61.67} & \textbf{48.72} & 61.54 & 12.77 & 34.04 & 70.21 & 50.64 & 19.23 & 84.62 & \textbf{69.23} & 28.12 \\
\bottomrule
\end{tabular}
}
\caption{Comparison with general-purpose, specialized long-video, and medical MLLMs on \bench{}. Integers in the Input column denote frame counts; 1 FPS denotes uniform one-frame-per-second input. Hit reports evidence availability over the 1,243 questions with localized evidence, using saved frame traces when available and otherwise the row's input protocol. Accuracy is reported in percentage, and task abbreviations follow \bench{}.}
\label{tab:main_ablation}
\end{table*}

We organize the evaluation around four questions:
\begin{itemize}
\item \textbf{RQ1.} How effective is \ours{} for long medical video understanding?
\item \textbf{RQ2.} Does evidence-guided training help an MLLM ground its answer in selected evidence?
\item \textbf{RQ3.} Does coarse-to-fine evidence-unit sampling improve evidence selection and downstream QA?
\item \textbf{RQ4.} When does better evidence selection translate into better answers, and what bottlenecks remain?
\end{itemize}

\subsection{Evaluation Setup}

We evaluate on \bench{}, which contains 1,253 multiple-choice questions over 340 full-procedure medical videos~\citep{du2026medhorizon}. Overall accuracy is the primary QA metric. Evidence hit rate records whether at least one selected frame falls within an annotated evidence window using a 0.5-second tolerance. Controlled sampling comparisons use the same evidence-trained MLLM and a 64-frame budget; other baselines follow the input settings reported in \tabref{tab:main_ablation}.

\subsection{RQ1: \ours{} Achieves the Best Overall Performance}

\ours{} reaches 49.32\% overall accuracy (\tabref{tab:main_ablation}), the highest non-oracle result among the evaluated methods and 8.22 points above Gemini-3.1-Pro-Preview. It also outperforms the evaluated open-source, specialized long-video, and medical MLLMs under their respective \bench{} input settings.

\subsection{RQ2: Evidence-Guided Training Improves Evidence-Conditioned Answering}

\begin{figure}[t]
\centering
\includegraphics[width=\linewidth]{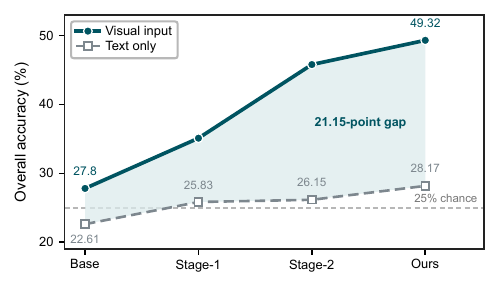}
\caption{Visual-input accuracy improves substantially across stages, whereas text-only accuracy remains near the 25\% random-choice level. The visual--text gap widens from 5.19 points for the base MLLM to 21.15 points for the complete system.}
\label{fig:training_progression}
\end{figure}

The stage-wise diagnostic in \figref{fig:training_progression} shows that evidence--language alignment improves the base MLLM, while answer-token instruction tuning provides the larger subsequent gain. Across the four checkpoints, visual-input accuracy rises from 27.80\% to 49.32\%, whereas text-only accuracy rises from 22.61\% to 28.17\%; the gap therefore widens from 5.19 to 21.15 points.

Under identical uniform 64-frame inputs, evidence-guided training improves accuracy by 9.18 points. The final text-only result remains only 3.17 points above the 25\% random-choice level. Together, these controls indicate that the gains are primarily driven by visual evidence rather than answer-only shortcuts.

\subsection{RQ3: Evidence-Unit Sampling Improves Hit Rate and QA}

\begin{table}[htbp]
  \centering
  \resizebox{\columnwidth}{!}{%
    \begin{tabular}{lcc}
      \toprule
      \textbf{Method} & \textbf{Hit Rate (\%)} & \textbf{Overall Acc. (\%)} \\
      \midrule
      Uniform Sampling      & 40.75 & 45.17 \\
      Random Sampling       & 37.72 & 40.22 \\
      Semantic Matching     & 39.81 & 43.11 \\
      Explicit-Time Routing & 61.35 & 46.24 \\
      Evidence-Unit Sampler & \textbf{69.43} & \textbf{49.32} \\
      \bottomrule
    \end{tabular}%
  }
  \caption{Sampling strategies on \bench{} under the same evidence-trained MLLM and 64-frame budget.}
  \label{tab:sampling_comparison}
\end{table}

Relative to uniform sampling, the \sampler{} raises hit rate from 40.75\% to 69.43\% (+28.68) and accuracy from 45.17\% to 49.32\% (+4.15) under a fixed MLLM (\tabref{tab:sampling_comparison}). Neither random sampling nor semantic matching surpasses uniform sampling under this protocol. Compared with explicit-time routing alone, the complete sampler improves hit rate by 8.08 points and accuracy by 3.08 points.

\begin{figure}[t]
\centering
\includegraphics[width=\linewidth]{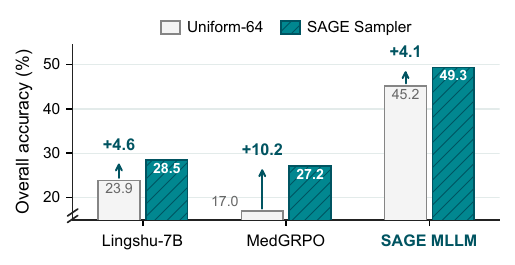}
\caption{Evidence-unit sampling improves overall accuracy for all three evaluated MLLMs under the same 64-frame budget. Arrows show absolute gains over uniform sampling.}
\label{fig:cross_model_sampler}
\end{figure}



\begin{figure}[t]
\centering
\includegraphics[width=\linewidth]{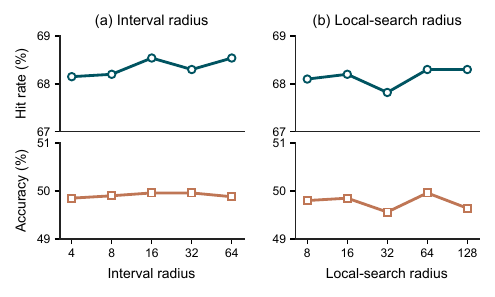}
\caption{One-factor-at-a-time sensitivity to the temporal-suppression and local-search caps, with the other cap held fixed. Hit rate uses a shared 67--69\% range and accuracy a shared 49--51\% range across both sweeps.}
\label{fig:hyperparameter_sensitivity}
\end{figure}

Evidence-unit sampling improves all three evaluated medical MLLMs, with gains ranging from 4.1 to 10.2 points (\figref{fig:cross_model_sampler}). With cached candidate features, the \sampler{} adds 61.4 ms per question, approximately 0.5\% of reader inference time (\tabref{tab:medhorizon_comparison_full}). Both metrics vary by less than 0.5 points across the tested radii (\figref{fig:hyperparameter_sensitivity}).

\begin{table}[t]
  \centering
  \resizebox{\columnwidth}{!}{%
  \begin{tabular}{lcccc}
    \toprule
    \textbf{Method} & \textbf{Sampler (ms/q)} & \textbf{Total (s/q)} & \textbf{Hit (\%)} & \textbf{Acc. (\%)} \\
    \midrule
    Uniform Sampling      & negl. & 11.55 & 40.75 & 45.17 \\
    Explicit-Time Routing & 60.2  & 11.62 & 61.35 & 46.24 \\
    \sampler{}                     & 61.4  & 11.61 & \textbf{69.43} & \textbf{49.32} \\
    \bottomrule
  \end{tabular}
  }
  \caption{Cached-feature sampler selection cost and reader inference cost on \bench{}, together with evidence hit rate and overall accuracy.}
  \label{tab:medhorizon_comparison_full}
\end{table}

\begin{table}[t]
\centering
\small
\begin{tabular}{llcc}
\toprule
\textbf{MLLM} & \textbf{Sampling} & \textbf{Hit (\%)} & \textbf{Acc. (\%)} \\
\midrule
SFT & Uniform-64 & 40.75 & 35.99 \\
SFT & \sampler{} & 69.43 & 37.48 \\
\midrule
Evidence-trained & Uniform-64 & 40.75 & 45.17 \\
Evidence-trained & \sampler{} & \textbf{69.43} & \textbf{49.32} \\
\bottomrule
\end{tabular}
\caption{Crossed comparison of sampling strategy and MLLM training under a 64-frame budget.}
\label{tab:access_grounding_interaction}
\end{table}

\subsection{RQ4: Evidence Selection and MLLM Training Interact; Oracle Evidence Leaves Residual Error}

\begin{figure}[!t]
\centering
\includegraphics[width=\linewidth]{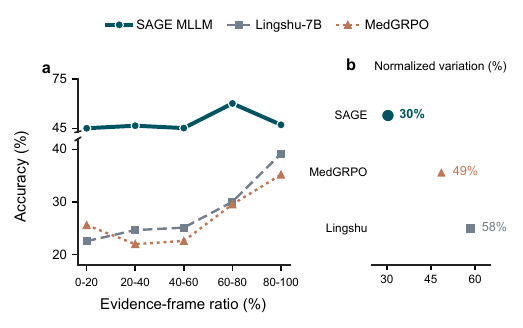}
\caption{Evidence-density sensitivity under identical sampled frames. \textbf{(a)} Raw accuracy across evidence-frame-ratio groups; the broken y-axis uses 18--42\% and a compressed 45--75\% range. \textbf{(b)} Min--max accuracy span normalized by overall accuracy. Evidence-frame ratio is the fraction of sampled frames inside ground-truth evidence windows.}
\label{fig:support_density}
\end{figure}

The sampler's effect depends on how the MLLM is trained. With the SFT MLLM, increasing hit rate from 40.75\% to 69.43\% raises accuracy by 1.49 points; with the evidence-trained MLLM, the same hit-rate increase raises accuracy by 4.15 points. The resulting 2.66-point differential effect shows that better evidence selection helps both readers, but yields a larger downstream QA gain when the MLLM has been trained to interpret and use the selected evidence (\tabref{tab:access_grounding_interaction}).

The \ours{} MLLM attains the highest raw accuracy in every observed evidence-density group. In the lowest-ratio group, it reaches 45.12\%, compared with 25.61\% for MedGRPO and 22.56\% for Lingshu-7B. Both baselines rise sharply in the highest-ratio groups, whereas the \ours{} MLLM remains above 45\% throughout and has the smallest normalized min--max variation: 30\%, versus 49\% for MedGRPO and 58\% for Lingshu-7B (\figref{fig:support_density}). Because all three MLLMs receive the same sampled frames, this pattern is consistent with lower sensitivity to evidence density and stronger use of sparse relevant evidence. The non-monotonic trend, with the \ours{} MLLM peaking in the 60--80\% group rather than the 80--100\% group, further suggests that evidence density alone does not determine QA accuracy.

The diagnostic oracle-evidence input reaches 52.19\%, only 2.87 points above the learned sampler. This annotated-evidence input is not a theoretical upper bound because it may omit useful local context, but the substantial error that remains under this favorable evidence condition indicates that further gains require better evidence interpretation and evidence-conditioned reasoning in addition to evidence selection.
\section{Conclusion}
We presented \ours{}, a video-to-unit-to-frame framework that samples evidence units and trains an MLLM to answer from them; controlled comparisons on \bench{} show complementary gains from evidence access and reader training, with diagnostic oracle results exposing remaining reasoning limits.

\bibliography{refs}

\end{document}